\documentclass[10pt,twocolumn,letterpaper]{article}
\usepackage{cvpr}
\usepackage{colortbl}
\usepackage{flafter}
\usepackage{afterpage}
\usepackage{stfloats}
\usepackage{float}
\usepackage{pifont}
\usepackage{xcolor}
\usepackage{booktabs}
\usepackage{array}
\usepackage{tabularx}
\usepackage{multirow}
\usepackage{amsmath}
\usepackage{amssymb}
\usepackage[accsupp]{axessibility}
\definecolor{cvprblue}{rgb}{0.21,0.49,0.74}
\usepackage[pdfversion=1.7,pagebackref,breaklinks,colorlinks,allcolors=cvprblue]{hyperref}
\def\confName{CVPR}
\def\confYear{2027}
\title{General-to-Specific Knowledge Transfer: Modality-Aware On-Policy Distillation for Compact RGB-T Vision-Language Models}
\author{
Jiawen Xi$^{1}$ \quad Tianyi Zhao$^{1}$ \quad Xue Yang$^{2}$ \quad Maoxun Yuan$^{1}$ \quad Xingxing Wei$^{1}$\\[4pt]
$^{1}$Beihang University \qquad $^{2}$Shanghai Jiao Tong University
}
\begin{document}
\maketitle
\begin{abstract}
RGB and thermal infrared (TIR) images provide complementary visual evidence for vision-language understanding, yet deploying large RGB-T models on resource-constrained platforms remains challenging.
On-policy distillation (OPD) offers a promising way to transfer their capabilities to compact students, but it faces two challenges: a teacher may perform worse with paired RGB-T inputs than with a single modality, while conventional OPD aligns only joint predictions and does not explicitly preserve modality-specific contributions or cross-modal interactions.
To address these challenges, we propose \emph{Modality-Aware On-Policy Distillation} \textbf{(MA-OPD)}, evaluating the same student-generated response under different conditions.
Specifically, \emph{Modality-Specific Distillation} (MSD) estimates modality reliability to selectively transfer reliable modality-specific knowledge, while \emph{Cross-modal Interaction Distillation} (CID) isolates and aligns cross-modal interactions beyond independent modality contributions.
Together, they provide structured supervision for transferring complementary RGB-T knowledge without introducing additional inference-time parameters.
Experiments on five RGB-T benchmarks spanning visual grounding and question answering demonstrate that MA-OPD enables compact students to better exploit complementary RGB-T information by preserving reliable modality-specific knowledge while learning cross-modal interactions, achieving superior performance over existing on-policy distillation methods on multiple visual grounding benchmarks.
\end{abstract}

\section{Introduction}
\label{sec:introduction}

\begin{figure}[t]
    \centering
    \makebox[\columnwidth][c]{\includegraphics[width=1.02\columnwidth]{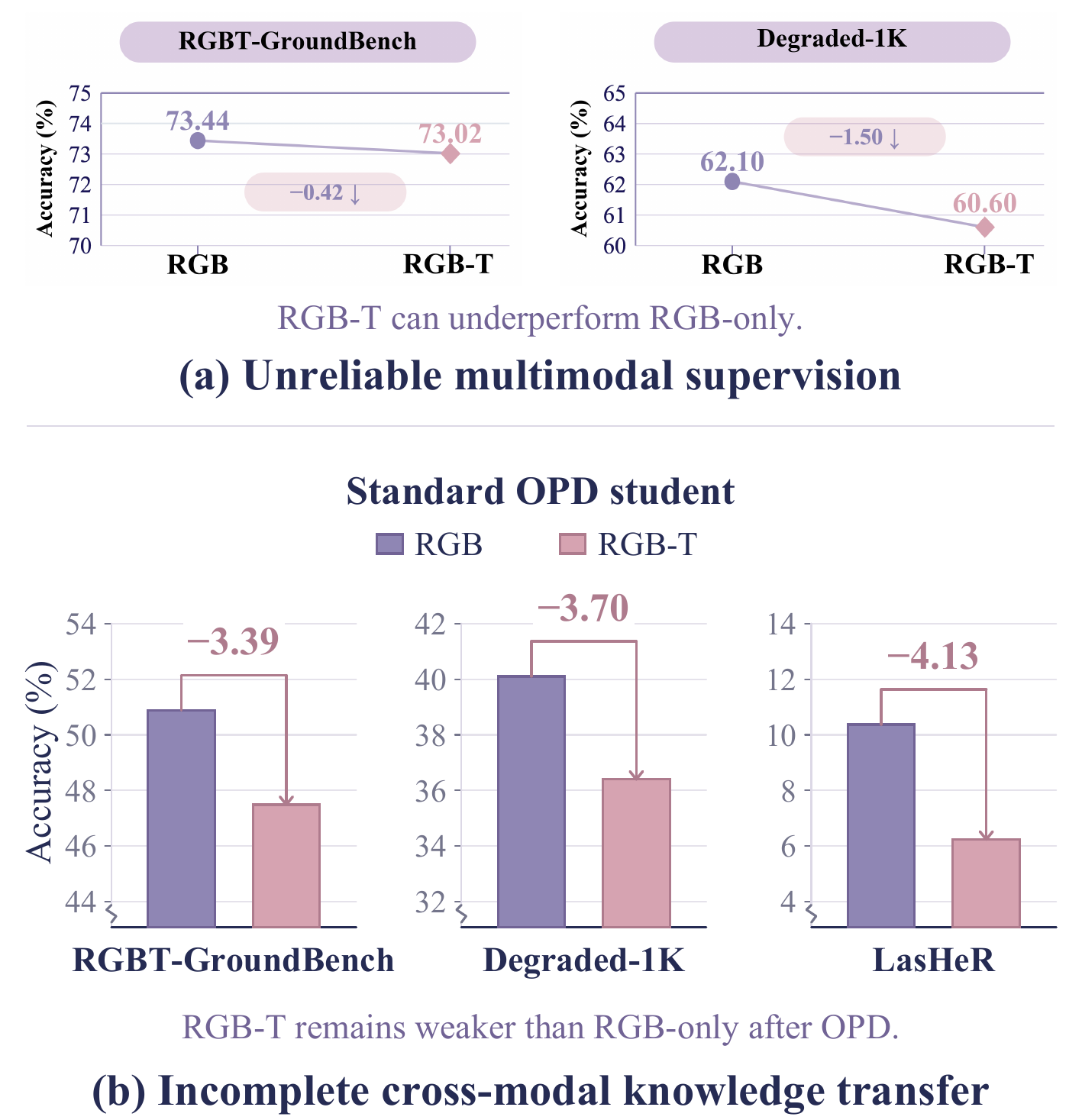}}
    \caption{\textbf{Two challenges in RGB-T vision-language models distillation.}
    (a) Performance of the Qwen3.5-9B teacher on RGBT-GroundBench and Degraded-1K. (b) Performance of the Standard OPD student on RGBT-GroundBench, Degraded-1K, and LasHeR. Accuracy is measured by Acc@IoU$\geq0.5$ (\%), with annotations indicating the RGB-T minus RGB difference. }

    \label{fig:intro_motivation}
    \vspace{-2mm}
\end{figure}

Recent advances in multimodal large language models (MLLMs) \cite{ye2025mplugowl3,zhu2025internvl3,li2025llavaonevision} have demonstrated remarkable capabilities in visual perception, understanding, and reasoning, enabling a wide range of vision-language tasks, such as visual question answering \cite{antol2015vqa,shah2019kvqa} and visual grounding \cite{xiao2024hivg,xiao2024oneref}. Benefiting from their powerful semantic understanding and instruction-following capabilities, MLLMs have been increasingly extended to RGB-Thermal vision-language tasks \cite{zhao2026rgbtgroundbench,majeedi2026dualvision}. By integrating rich visual textures from RGB images with thermal (T) information provided by infrared images, these models are able to achieve robust understanding and perception under challenging environmental conditions. Despite these advances, the impressive capabilities of MLLMs often come at the cost of substantial computational and memory requirements, making their deployment on resource-constrained platforms particularly challenging. Therefore, it is essential to develop compact RGB-T vision-language models that retain the advanced perception and reasoning capabilities inherent in multimodal large language models (MLLMs).

Knowledge distillation (KD) \cite{hinton2015distilling} has emerged as an effective approach for transferring knowledge from powerful teacher models to lightweight students. Existing multimodal KD methods primarily focus on aligning intermediate representations \cite{chen2023enhanced,liu2025multimodal} or mimicking teacher predictions \cite{huo2024c,jin2023multi}, while relying on fixed training trajectories that may differ from those encountered during student inference. To address this limitation, On-Policy Distillation (OPD) \cite{agarwal2024policy} enables students to learn from teacher feedback on their self-generated responses, effectively reducing the training-inference discrepancy and facilitating knowledge transfer from large MLLMs to compact models.

However, directly applying OPD to transfer knowledge from general-purpose MLLMs to compact RGB-T vision-language models faces two critical challenges.

\noindent\textbf{Challenge 1:  Unreliable multimodal supervision.} As illustrated in Fig.~\ref{fig:intro_motivation}(a), the experimental results reveal that general-purpose MLLMs can exhibit inferior performance with paired RGB-T inputs compared to single-modality inputs. Consequently, directly distilling joint predictions may propagate suboptimal fusion behaviors while overlooking reliable modality-specific knowledge from teachers.

\noindent\textbf{Challenge 2: Incomplete cross-modal knowledge transfer.} As illustrated in Fig.~\ref{fig:intro_motivation}(b), conventional OPD primarily aligns the teacher's joint prediction distributions without explicitly distinguishing individual modality contributions from their interactions. Therefore, students may imitate the teacher's final predictions without adequately capturing the underlying cross-modal relationships, limiting their ability to effectively exploit complementary RGB-T information.

To address these challenges, we propose \textbf{M}odality-\textbf{A}ware \textbf{O}n-\textbf{P}olicy \textbf{D}istillation (\textbf{MA-OPD}), a novel framework for transferring the visual understanding capabilities of general-purpose MLLMs to compact RGB-T vision-language models. Specifically, MA-OPD evaluates the same student-generated response under four modality conditions, including RGB-T, RGB-only, T-only, and language-only, to provide structured supervision beyond conventional joint prediction matching. First, we introduce \textbf{M}odality-\textbf{S}pecific \textbf{D}istillation (\textbf{MSD}), which estimates modality reliability based on the teacher's predictive contributions under different modality conditions, enabling the selective transfer of reliable modality-specific knowledge. Furthermore, we develop \textbf{C}ross-modal \textbf{I}nteraction \textbf{D}istillation (\textbf{CID}) to explicitly characterize and align the interactions between RGB and TIR modalities by disentangling their independent contributions from joint predictions. By integrating these complementary objectives into a unified on-policy framework, MA-OPD facilitates both modality-specific knowledge transfer and cross-modal interaction learning without introducing additional parameters.
Our contributions in this paper are summarized as follows:

\ding{202} We investigate the challenges of transferring knowledge from general-purpose MLLMs to compact RGB-T models, and introduce an OPD-based distillation method tailored to RGB-T vision-language tasks for the first time.

\ding{203} We propose a novel MA-OPD framework, which integrates modality-specific distillation and cross-modal interaction distillation to selectively transfer reliable modality knowledge and explicitly preserve cross-modal relationships along student-generated trajectories.

\ding{204} Extensive experiments on five RGB-T benchmarks covering visual grounding and question answering demonstrate the effectiveness of MA-OPD, achieving superior performance over existing on-policy distillation methods on multiple grounding benchmarks.

\section{Related Work}
\label{sec:related}

\subsection{RGB-T Perception and Reasoning}
\label{sec:rgbt_perception}

RGB-T perception has largely focused on detection~\citep{yuan2024c2former,zhao2026rsdet,zhao2025m2dlif,yuan2022tsfad,yuan2024cagt}, tracking~\citep{lu2024breaking}, and segmentation~\citep{yuan2025unirgbir}, exploiting complementary RGB and thermal information to improve visual predictions.
Recent advances in multimodal large language models (MLLMs) have introduced natural-language interaction and semantic reasoning, enabling a single model to support multiple vision-language tasks through different instructions~\citep{dai2023instructblip}.
DualVision provides an initial exploration of this paradigm for RGB-T perception by fusing RGB and thermal image features before feeding them into a pretrained MLLM for visual question answering~\citep{majeedi2026dualvision}.
However, RGB-T perception is often required on edge platforms such as unmanned aerial vehicles and mobile robots, where limited compute and memory budgets and strict latency requirements make large general-purpose MLLMs difficult to deploy directly.
Compact RGB-T models that balance deployment efficiency with task capability are therefore needed for edge applications.

\subsection{Distillation for Compact Models}
\label{sec:compact_distillation}
Knowledge distillation transfers knowledge from a teacher to a student, offering a practical route to adapting general-purpose large models into compact task-specific models.

\noindent\textbf{Offline Distillation.}
Offline distillation transfers teacher knowledge through predefined responses, predictive distributions, or intermediate representations.
For example, SeqKD trains students on teacher-generated responses~\citep{kim2016sequence}, while LLaVA-KD further transfers multimodal representations among visual tokens~\citep{cai2025llavakd}.
However, we observe that a general-purpose teacher can perform worse with joint RGB-T inputs than with RGB-only inputs on some tasks, indicating that its joint predictions do not always fully reflect its existing single-modality capabilities.
Matching only joint-input predictions cannot constrain the transfer of knowledge available under other input conditions.

\noindent\textbf{On-Policy Distillation.}
OPD obtains teacher feedback along student-generated trajectories, reducing the distribution mismatch between fixed training sequences and the trajectories encountered during student inference~\citep{agarwal2024policy}.
Recent methods further strengthen visual supervision: VA-OPD emphasizes visually advantage supervision signals~\citep{liu2026vaopd}, S-OPD enhances student perceptual learning~\citep{liu2026sopd}, and Vision-OPD transfers crop-conditioned perception to a full-image response policy~\citep{yuan2026vision}.
However, these visual OPD methods primarily improve supervision through visual contrasts, image perturbations, or local crops; they are not specifically designed for multiple visual modalities and do not explicitly model differences in the knowledge exhibited by a teacher under different sensor inputs.

\section{Modality-Aware On-Policy Distillation}
\label{sec:method}

\begin{figure*}[!t]
    \centering
    \includegraphics[width=\textwidth]{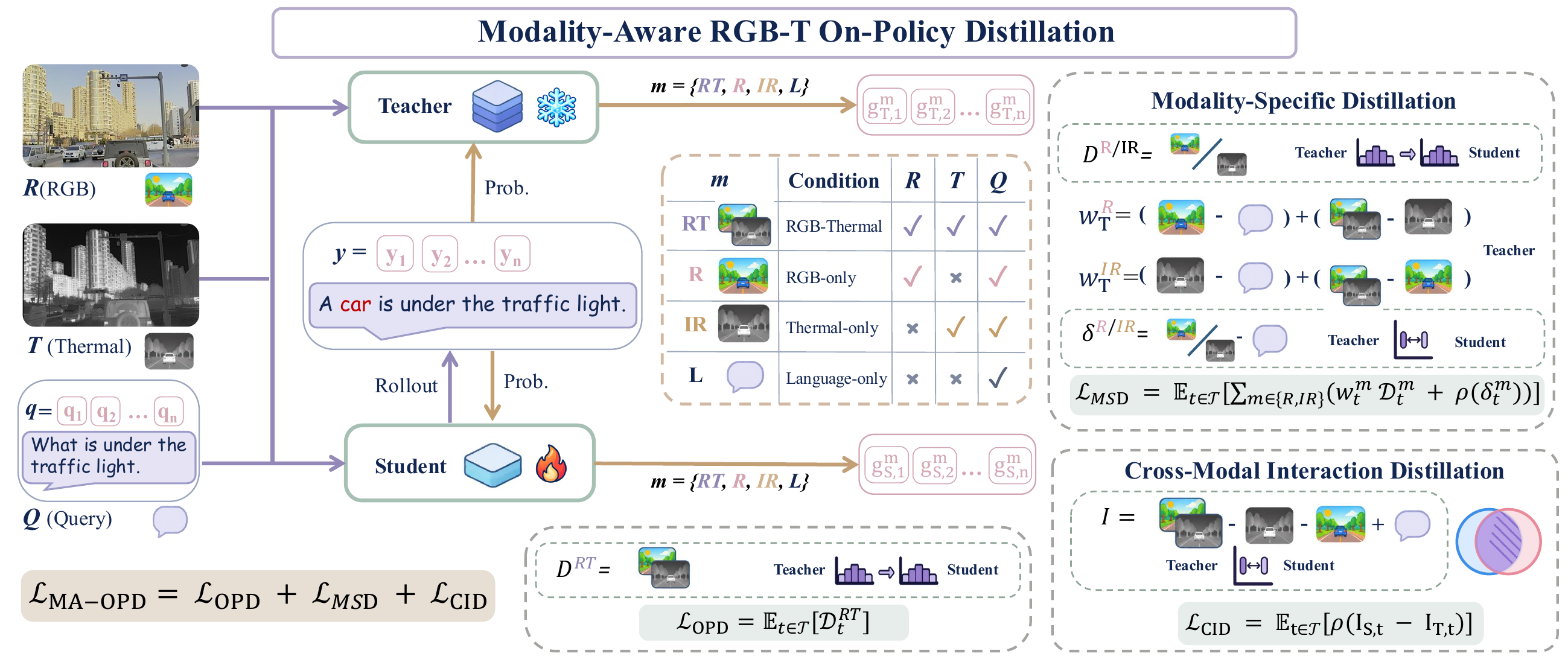}
    \vspace{-2mm}
    \caption{
    Overview of Modality-Aware On-Policy Distillation framework.
    The student generates one on-policy response from the joint RGB-T input, and the teacher and student rescore it under joint RGB-T, RGB-only, thermal-only, and language-only conditions.
    These condition-specific predictions define objectives for joint prediction, modality-specific responses, and cross-modal interaction.
    }
    \label{fig:method}
    \vspace{-3mm}
\end{figure*}

Our framework is summarized as Figure~\ref{fig:method}, which combines joint RGB-T prediction matching, modality-specific distillation, and cross-modal interaction distillation along the same student-generated response.

\subsection{Preliminaries and Formulation Definition}
\label{sec:preliminaries}
\label{sec:joint}

\ding{202} \textbf{Preliminaries.}
Given an RGB image $R$, a thermal image $T$, and a question $q$, we transfer knowledge from a frozen teacher $p_T$ to a compact student $p_S$ via on-policy distillation (OPD). OPD obtains teacher feedback on student-generated responses, reducing mismatch between training and inference trajectories~\citep{agarwal2024policy}. Recent multimodal OPD methods strengthen supervision through visual contrasts, student-side perceptual constraints, or crop-conditioned feedback~\citep{liu2026vaopd,liu2026sopd,yuan2026vision}. We transfer modality-specific knowledge and cross-modal interactions between RGB and thermal observations. Rather than matching joint predictions, we evaluate the same student-generated response under different modality conditions to characterize predictive effects.

\ding{203} \textbf{Formulation Definition.}
Given the paired RGB-T input, the student first generates an on-policy response:
\[
y=(y_1,\ldots,y_N)\sim p_S(\cdot\mid R,T,q).
\]
To investigate how different input modalities influence the model's predictions, we consider four input conditions: joint RGB-T ($RT$), RGB-only ($R$), thermal-only ($IR$), and language-only ($L$). Specifically, we denote their corresponding visual inputs as $\mathcal V_{RT}=(R,T)$, $\mathcal V_R=R$, $\mathcal V_{IR}=T$, and $\mathcal V_L=\varnothing$. The language-only condition removes visual observations and serves as a reference for characterizing the predictive effects introduced by visual modalities. Both the teacher and student evaluate the same sampled response under all four conditions, rather than generating separate modality-specific trajectories. 

The language-only condition provides a fixed reference for separating visual evidence from the model's linguistic prior. For any condition $m$, the difference $g_X^m-g_X^L$ measures the change induced by the visual input while keeping $q$ and $y_{<t}$ unchanged. Because the same response prefix and valid-token mask are reused across $RT$, $R$, $IR$, and $L$, condition differences are measured on a common on-policy trajectory rather than across independently sampled responses. These scores are later used at each position to estimate modality reliability and interaction effects.

At each valid response position $t\in\mathcal T$, where $\mathcal T$ excludes invalid or masked tokens, both models evaluate the next-token distribution conditioned on the corresponding input and the same response prefix. For model $X\in\{T,S\}$ and input condition $m\in\{RT,R,IR,L\}$, we define the next-token distribution and sampled-token log-probability as
\[
\begin{aligned}
p_X^m &= p_X(\cdot\mid\mathcal V_m,q,y_{<t}),\\
g_{X,t}^m &= \log p_X(y_t\mid\mathcal V_m,q,y_{<t}).
\end{aligned}
\]
Here, $p_X^m$ characterizes the full predictive distribution, whereas $g_{X,t}^m$ measures the model's confidence in the token actually generated by the student. These two representations provide complementary views of the model's predictions and serve as the basis for distribution-level and response-level alignment.

We measure the token-level discrepancy between the teacher and student distributions under condition $m$ using forward KL divergence:
\[
\mathcal D_t^m
=
D_{\mathrm{KL}}(p_T^m\parallel p_S^m).
\]
The standard joint-input OPD objective can be defined as
\[
\mathcal L_{\mathrm{OPD}}
=
\mathbb E_{t\in\mathcal T}
\left[\mathcal D_t^{RT}\right].
\]
It directly matches the student's joint RGB-T predictions to the teacher's, providing supervision for direct multimodal prediction. For brevity, we omit token subscripts where appropriate and use $\rho(x)=x^2$ for response alignment.

\subsection{Modality-Specific Distillation}
\label{sec:attribution}

The middle-right part of Fig.~\ref{fig:method} decomposes supervision into RGB and thermal branches. 
For each modality, we first estimate how strongly the teacher's token prediction depends on that modality and then use this estimate to control single-modality prediction matching. 
In parallel, we explicitly align the prediction change induced by introducing the modality relative to a language-only reference.

\ding{202} \textbf{Modality reliability estimation.}
For $m\in\{R,IR\}$, let $\bar m$ denote the other modality. 

We define its independent and conditional responses as
\begin{equation}
\begin{aligned}
M_X^{m,\mathrm{alone}}
&=g_X^m-g_X^L,\\
M_X^{m,\mathrm{joint}}
&=g_X^{RT}-g_X^{\bar m}.
\end{aligned}
\end{equation}

The $M_X^{m,\mathrm{alone}}$ measures how much adding modality $m$ changes the sampled-token support relative to the language-only prediction, whereas $M_X^{m,\mathrm{joint}}$ measures its additional effect when the other visual modality is already available. 
Together, they characterize the predictive contribution of modality $m$ under different input conditions.
To avoid estimating modality importance from only one aspect, we adopt a two-modality Shapley-style attribution:
\begin{equation}
a_X^m
=
\frac{1}{2}
\left(
M_X^{m,\mathrm{alone}}
+
M_X^{m,\mathrm{joint}}
\right).
\end{equation}
This attribution summarizes how strongly modality $m$ supports the current token across the two possible contexts.

We estimate the relative reliability of each modality based on the positive attribution of the teacher:
\begin{equation}
w_t^m
=
\frac{\max(a_{T,t}^m,0)}
{\sum_{j\in\{R,IR\}}\max(a_{T,t}^j,0)+\epsilon}.
\end{equation}

Consequently, supervision can shift between RGB and thermal evidence along the same response. Clipping negative attribution prevents a modality that reduces the teacher's support for the sampled token from receiving a positive reliability weight.

\ding{203} \textbf{Independent modality-response alignment.}
Reliability weighting determines how strongly the student should match each absolute single-modality prediction, but absolute prediction matching alone does not specify how much of that prediction is actually induced by the visual modality. 
Teacher and student may have different language priors and still produce similar predictions after seeing the same modality. 
We therefore explicitly align the independent modality responses shown in the lower part of the MSD block in Fig.~\ref{fig:method}:
\begin{equation}
\begin{aligned}
\delta_t^m
&=
M_{S,t}^{m,\mathrm{alone}}
-
M_{T,t}^{m,\mathrm{alone}}\\
&=
(g_{S,t}^m-g_{S,t}^L)
-
(g_{T,t}^m-g_{T,t}^L).
\end{aligned}
\end{equation}

The $\mathcal D_t^m$ aligns the teacher and student distributions under modality $m$ itself, answering \emph{what the model predicts when this modality is observed}. 
In contrast, $\rho(\delta_t^m)$ aligns the change relative to the language-only condition, answering \emph{how the modality changes the model's prediction}. 
This distinction is important because similar absolute predictions need not imply similar use of visual evidence.

This distinction determines which signal each term supervises. Distribution matching under $m$ constrains the student's full conditional prediction at each sampled response prefix, whereas response alignment removes the language-only component before measuring modality use. A student can therefore be penalized even when its absolute RGB or thermal prediction looks similar to the teacher but is supported by a different language prior. The signals remain token-level and can vary across positions, allowing the objective to emphasize modality evidence only where it changes the sampled response.

We use the independent response rather than the Shapley-style attribution for this alignment. The attribution $a_T^m$ combines independent and joint contexts and is therefore appropriate for estimating reliability, whereas $M_X^{m,\mathrm{alone}}$ isolates the first-order effect of a single modality relative to the language-only reference, without mixing it with cross-modal interaction. This keeps the modality-specific and interaction objectives conceptually separated.

The modality-specific distillation objective is defined as
\begin{equation}
\mathcal L_{\mathrm{MSD}}
=
\mathbb E_{t\in\mathcal T}
\left[
\sum_{m\in\{R,IR\}}
\left(
w_t^m\mathcal D_t^m
+
\rho(\delta_t^m)
\right)
\right].
\end{equation}
As summarized in the MSD block of Fig.~\ref{fig:method}, the lower term selectively transfers reliable single-modality predictions, while the upper explicitly transfers the prediction response attributable to that modality.

\subsection{Cross-Modal Interaction Distillation}
\label{sec:distillation}

Modality-specific supervision characterizes how RGB and thermal observations affect the prediction individually, but it does not determine what happens when both observations are presented together. 
The bottom-right block of Fig.~\ref{fig:method} therefore isolates the response that cannot be explained by simply adding the two independent modality effects.

We define the cross-modal interaction residual of model $X$ as the second-order response difference
\[
I_X
=
g_X^{RT}-g_X^R-g_X^{IR}+g_X^L.
\]
This inclusion--exclusion form removes the two single-modality responses from the joint prediction while adding back the shared language-only reference. Under a fixed response prefix and question, $I_X=0$ indicates that the joint response is additive relative to the language reference. A non-zero residual instead indicates that observing the two modalities together changes the prediction beyond the sum of their independent contributions. The residual can therefore represent complementary evidence, redundancy, or conflict between RGB and thermal observations.

We do not assume that the teacher's cross-modal interaction is always beneficial. 
This is especially relevant under negative fusion. 
Rather than rewarding a positive interaction, $\mathcal L_{\mathrm{CID}}$ constrains the student to reproduce the teacher's \emph{interaction structure} after the modality-specific effects have been modeled by $\mathcal L_{\mathrm{MSD}}$. 
We align the interaction residuals of the teacher and student with

\[
\mathcal L_{\mathrm{CID}}
=
\mathbb E_{t\in\mathcal T}
\left[
\rho\left(I_{S,t}-I_{T,t}\right)
\right].
\]

\subsection{Overall Training Objective}

The complete objective is the sum of the three complementary targets:
\[
\boxed{
\mathcal L_{\mathrm{MA\_OPD}}
=
\mathcal L_{\mathrm{OPD}}
+
\mathcal L_{\mathrm{MSD}}
+
\mathcal L_{\mathrm{CID}}.
}
\]
As emphasized in Fig.~\ref{fig:method}, all three objectives are constructed from the same student-generated response. 
Thus, the additional modality conditions require only re-scoring the existing trajectory rather than generating separate RGB, thermal, or language-only rollouts. 
All teacher predictions and reliability weights are detached during the student update.

The complete objective decomposes the joint response into a language reference, two modality-specific responses, and a cross-modal interaction residual:
\[
g_X^{RT}=g_X^L+M_X^{R,\mathrm{alone}}+M_X^{IR,\mathrm{alone}}+I_X.
\]
Joint-output matching alone can therefore hide compensating errors among these components. Modality-aware distillation constrains each component using the same on-policy response, while preserving their distinct predictive roles.

\begingroup
\makeatletter
\setlength{\@dblfptop}{0pt}
\makeatother
\section{Experiments}
\label{sec:experiments}

\begin{table*}[t]
\centering
\caption{Paired RGB-T benchmark results (\%). Reference and lightweight VLMs use their native model interfaces. RGBT-GroundBench, Degraded-1K, and LasHeR report Acc@IoU$\geq0.5$; RGB-Th reports skill-macro accuracy; DV-500 reports answer accuracy.}
\label{tab:main_results}
\setlength{\tabcolsep}{3pt}
\renewcommand{\arraystretch}{1}
\small
\resizebox{\textwidth}{!}{\begin{tabular}{ll*{6}{c}}
\toprule
Method & Venue & GroundBench~$\uparrow$ & Degraded-1K~$\uparrow$ & RGB-Th $\uparrow$ & DV-500 $\uparrow$ & LasHeR $\uparrow$ & Macro Avg. $\uparrow$ \\
\midrule
\textit{Reference models} & & & & & & & \\
\textbf{Teacher (Qwen3.5-9B)}~\citep{qwen2026qwen35} & \raisebox{-0.18\height}{\includegraphics[height=0.9em]{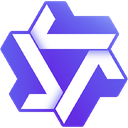}}\,'26 & 73.02 & 60.60 & 67.13 & 90.80 & 37.14 & 65.74 \\
\textbf{Student (Qwen3.5-0.8B)}~\citep{qwen2026qwen35} & \raisebox{-0.18\height}{\includegraphics[height=0.9em]{figures/venue_icons/qwen.png}}\,'26 & 27.79 & 14.60 & 62.59 & 90.40 & 5.35 & 40.15 \\
\midrule
\textit{Lightweight VLM references } & & & & & & & \\
mPLUG-Owl3-1B~\citep{ye2025mplugowl3} & \raisebox{-0.18\height}{\includegraphics[height=0.9em]{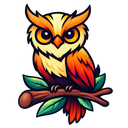}}\,'25 & 0.00 & 0.00 & 44.44 & 67.80 & 0.00 & 22.45 \\
InternVL3-1B~\citep{zhu2025internvl3} & \raisebox{-0.18\height}{\includegraphics[height=0.9em]{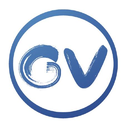}}\,'25 & 13.06 & 8.00 & 47.04 & 78.60 & 0.04 & 29.35 \\
InternVL3.5-1B~\citep{wang2025internvl35} & \raisebox{-0.18\height}{\includegraphics[height=0.9em]{figures/venue_icons/internvl.png}}\,'25 & 22.20 & 9.10 & 58.75 & 81.00 & 3.31 & 34.87 \\
SmolVLM2-256M~\citep{shukor2025smolvlm} & \raisebox{-0.18\height}{\includegraphics[height=0.9em]{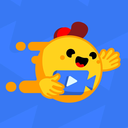}}\,'25 & 0.00 & 0.00 & 53.70 & 53.00 & 0.00 & 21.34 \\
SmolVLM2-500M~\citep{shukor2025smolvlm} & \raisebox{-0.18\height}{\includegraphics[height=0.9em]{figures/venue_icons/smolvlm2.png}}\,'25 & 0.00 & 0.00 & 51.99 & 64.20 & 0.00 & 23.24 \\
LLaVA-OV-0.5B~\citep{li2025llavaonevision} & \raisebox{-0.18\height}{\includegraphics[height=0.9em]{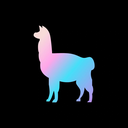}}\,'25 & 0.40 & 0.30 & 39.01 & 70.80 & 0.20 & 22.14 \\
\midrule
\textit{Offline distillation} & & & & & & & \\
SeqKD~\citep{kim2016sequence}  & EMNLP'16 & 41.29 & 32.40 & \textbf{62.96} & 90.00 & 9.22 & 47.17 \\
DistiLLM-2~\citep{ko2025distillm2}  & ICML'25 & 46.40 & 36.90 & \underline{62.95} & 89.60 & 11.43 & 49.46 \\
HPD~\citep{zhu2026hpd}  & ICML'26 & 42.73 & 33.50 & 62.83 & 90.40 & 9.22 & 47.74 \\
CKD~\citep{lu2024breaking}  & MM'24 & 30.08 & 18.20 & 62.47 & 90.20 & 5.84 & 41.36 \\
M$^2$D~\citep{zhao2025m2dlif}  & ICCV'25 & 30.69 & 18.80 & 62.71 & 89.80 & 5.88 & 41.58 \\
AMFD~\citep{chen2025amfd}  & TMM'25 & 30.30 & 17.30 & 62.34 & 89.80 & 5.92 & 41.13 \\
\midrule
\textit{On-policy distillation} & & & & & & & \\
OPD ~\citep{agarwal2024policy} & ICLR'24 & 47.49 & 36.40 & 62.71 & 89.80 & 6.24 & 48.53 \\
VA-OPD~\citep{liu2026vaopd} & NeurIPS'26 & 59.65 & 50.30 & 62.09 & 90.20 & 12.00 & 54.85 \\
Vision-OPD~\citep{yuan2026vision} & NeurIPS'26 & 60.23 & 50.00 & \underline{62.95} & 89.20 & 12.33 & 54.94 \\
S-OPD~\citep{liu2026sopd} & arXiv'26 & \underline{61.02} & \underline{51.80} & 62.83 & \textbf{90.80} & \underline{13.39} & \underline{55.97} \\
\midrule
\rowcolor{black!10} \textbf{Ours} & - & \textbf{65.09} & \textbf{55.30} & 62.70 & \underline{90.60} & \textbf{16.86} & \textbf{58.11} \\
\bottomrule
\end{tabular}}
\end{table*}

\subsection{Experimental Setup}

\paragraph{Datasets and metrics.}
We evaluate on five RGB-T benchmarks: RGBT-GroundBench~\citep{zhao2026rgbtgroundbench}, Degraded-1K~\citep{zhao2026pairedinputslearningleverage}, RGB-Th~\citep{moshtaghi2025rgbth}, DV-500~\citep{majeedi2026dualvision}, and LasHeR~\citep{li2022lasher}. Degraded-1K is a controlled-degradation subset derived from RGBT-GroundBench, while DV-500 is the official 500-image-pair/500-question benchmark from DualVision.
RGBT-GroundBench and Degraded-1K use Acc@IoU$\geq0.5$, RGB-Th uses skill-macro question accuracy on 812 paired questions, and DV-500 uses answer accuracy.
For LasHeR, we uniformly sample ten aligned frames from each of 245 test sequences and report frame-level Acc@IoU$\geq0.5$ over the resulting 2.45k examples.
Our teacher and student checkpoints are evaluated under RGB-only, TIR-only, and paired RGB-T inputs; Table~\ref{tab:main_results} reports the paired condition and includes additional lightweight VLM references.

\noindent \textbf{Implementation details.}
We use Qwen3.5-9B as the frozen teacher and an SFT-initialized Qwen3.5-0.8B as the student. We train the student with AdamW in BF16 (batch size 32, learning rate $2\times10^{-6}$) for 64 updates using 2,048 training examples from RGBT-GroundBench and DV, with a 32-token rollout cap. The same student-generated trajectory is then rescored under four modality conditions.

\noindent \textbf{Baselines.}
For on-policy distillation, we compare MA-OPD with four representative baselines: Standard OPD, VA-OPD, S-OPD, and Vision-OPD. All methods follow the same training configuration as ours, providing a consistent basis for evaluating different on-policy distillation strategies. For offline distillation, we include SeqKD, DistiLLM-2~\citep{ko2025distillm2}, HPD~\citep{zhu2026hpd}, CKD~\citep{lu2024breaking}, M$^2$D~\cite{zhao2025m2dlif}, and AMFD~\citep{chen2025amfd}. All offline baselines are trained on the same training examples to ensure a consistent data setting for comparison.

\begin{table*}[t]
\centering
\scriptsize
\setlength{\tabcolsep}{4pt}
\renewcommand{\arraystretch}{1.15}
\captionof{table}{Ablation study of modality-specific and cross-modal interaction distillation under RGB, TIR, and paired RGB-T inputs. All distillation variants share the same SFT initialization. Grounding accuracy (\%) is measured using Acc@IoU$\geq0.5$ across all three benchmarks.}
\label{tab:grounding}
\footnotesize
\begingroup
\def\maTableRows{\toprule
\multirow{2}{*}{Method} & \multicolumn{3}{c}{RGBT-GroundBench $\uparrow$} & \multicolumn{3}{c}{Degraded-1K $\uparrow$} & \multicolumn{3}{c}{LasHeR $\uparrow$} \\
\cmidrule(lr){2-4}\cmidrule(lr){5-7}\cmidrule(lr){8-10}
& RGB & TIR & RGB-T & RGB & TIR & RGB-T & RGB & TIR & RGB-T \\
\midrule
SFT & 28.60 & 9.17 & 49.20 & 15.10 & 3.80 & 39.20 & 4.37 & 0.73 & 7.22 \\
Standard OPD & 50.88 & 40.64 & 47.49 & 40.10 & 13.10 & 36.40 & 10.37 & 4.45 & 6.24 \\
RGB-T OPD & 52.79 & 45.51 & 53.50 & 44.10 & 15.10 & 42.80 & 14.94 & 6.08 & 8.45 \\
Ours w/o INT & \underline{62.63} & 51.80 & \underline{63.21} & \underline{50.60} & 17.30 & \underline{53.30} & \textbf{20.37} & 9.63 & \underline{15.39} \\
Ours w/o MS & 60.98 & 50.33 & 61.35 & 49.70 & 17.00 & 52.00 & 18.90 & 8.69 & 13.55 \\
\midrule
\rowcolor{black!10}\textbf{MA-OPD (Ours)} & \textbf{63.23} & \textbf{52.16} & \textbf{65.09} & \textbf{51.50} & \textbf{17.60} & \textbf{55.30} & \textbf{20.37} & \textbf{10.08} & \textbf{16.86} \\
\bottomrule
}
\sbox0{\begin{tabular}{l*{9}{c}}\maTableRows\end{tabular}}
\setlength{\tabcolsep}{\dimexpr\tabcolsep+(\textwidth-\wd0)/20\relax}
\begin{tabular}{l*{9}{c}}
\maTableRows
\end{tabular}
\endgroup

\par\vspace{8pt}
    \centering
    \includegraphics[width=\textwidth]{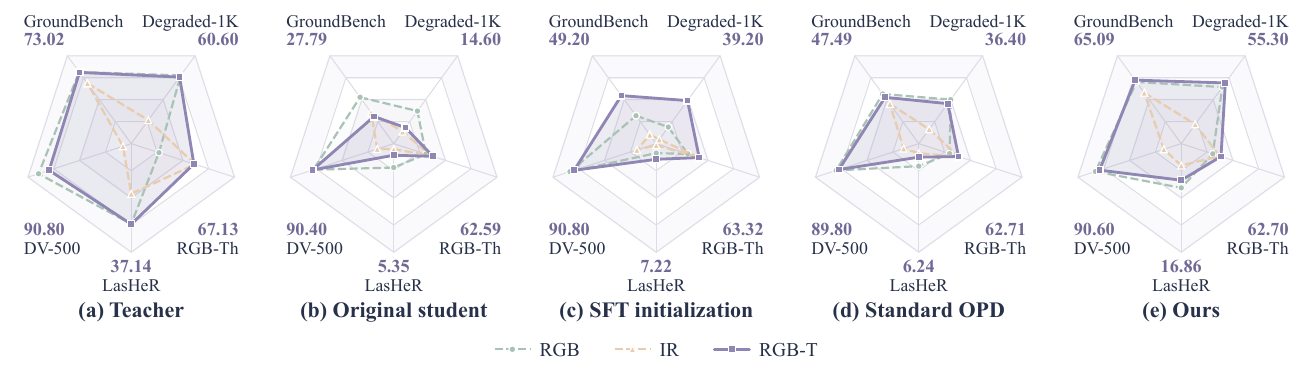}
    \vspace{-10pt}
    \captionof{figure}{Modality-wise performance across five benchmarks. Standard OPD and Ours share the same SFT initialization. Dataset-specific scales are shared across panels; purple numbers denote RGB-T scores.}
    \vspace{-10pt}
    \label{fig:fusion_analysis}
\end{table*}

\subsection{Main Results}

Table~\ref{tab:main_results} reports paired RGB-T performance across five benchmarks. The reference models reveal a substantial performance gap between large and compact VLMs, particularly on visual grounding: the Qwen3.5-0.8B student trails its 9B teacher by 45.23 and 46.00 percentage points on RGBT-GroundBench and Degraded-1K, respectively. Other lightweight VLMs also exhibit limited grounding and LasHeR performance, highlighting the difficulty of transferring RGB-T understanding capabilities to compact models.

Among the distillation methods, MA-OPD achieves the best performance on RGBT-GroundBench (65.09\%), Degraded-1K (55.30\%), and LasHeR (16.86\%), outperforming the strongest competing method, S-OPD, by 4.07, 3.50, and 3.47 percentage points. On RGB-Th and DV-500, MA-OPD achieves 62.70\% and 90.60\%, respectively, remaining within 0.26 and 0.20 percentage points of the best distillation results. Compared with standard OPD, MA-OPD improves the two grounding benchmarks by 17.60 and 18.90 percentage points, respectively, and LasHeR by 10.62 points, while maintaining comparable performance on the question-answering benchmarks. Overall, MA-OPD achieves the highest macro average among all distillation methods, reaching 58.11\% and outperforming S-OPD (55.97\%) by 2.14 percentage points. These results demonstrate that MA-OPD provides effective knowledge transfer for visual grounding while preserving the student's existing question-answering capabilities. And this pattern is consistent with the complementary roles of reliability-aware modality-specific supervision and explicit cross-modal interaction alignment in student learning.

\subsection{Ablation Studies}
\vspace{-15px}
\noindent \paragraph{Effect of individual components.}
Table~\ref{tab:grounding} reports grounding accuracy under RGB, TIR, and paired RGB-T inputs across three benchmarks. All variants share the same SFT initialization. Standard OPD aligns joint RGB-T predictions, while RGB-T OPD additionally introduces fixed RGB/TIR branches, improving paired accuracy from 47.49\%, 36.40\%, and 6.24\% to 53.50\%, 42.80\%, and 8.45\%, respectively. We further evaluate the contributions of the two proposed objectives. Removing modality-specific distillation (Ours w/o MS) reduces paired accuracy by 3.74, 3.30, and 3.31 percentage points across the three benchmarks, while removing cross-modal interaction distillation (Ours w/o INT) leads to drops of 1.88, 2.00, and 1.47 points, respectively. The larger MS ablation drops highlight the importance of preserving modality-specific evidence. Combining both objectives achieves the best results, reaching 65.09\%, 55.30\%, and 16.86\%.

\noindent \textbf{Modality-wise comparison.}
Figure~\ref{fig:fusion_analysis} compares the teacher, original student, SFT initialization, Standard OPD, and Ours across five benchmarks. RGB-T SFT improves paired-input accuracy over the original student, reflecting effective joint-input adaptation, but reduces single-modality performance. Starting from the same initialization, Standard OPD recovers RGB-only and TIR-only capabilities but yields limited paired-input gains. In contrast, Ours improves RGB-only, TIR-only, and paired RGB-T grounding accuracy over Standard OPD across all three grounding benchmarks, more closely matching the teacher. It also maintains comparable question-answering performance, achieving 62.70\% on RGB-Th and 90.60\% on DV-500. Nevertheless, paired RGB-T accuracy remains below RGB-only accuracy on LasHeR and DV-500, highlighting the task-dependent benefits of multimodal fusion.

\afterpage{\begin{table*}[t]
\centering
\noindent
\begin{minipage}[t]{0.485\textwidth}
\centering
\scriptsize
\captionof{table}{Student RGB-T accuracy on teacher-defined groups (\%). All pools RGBT-GroundBench, Degraded-1K, DV-500, and RGB-Th, weighted by sample count. \ding{51}: correct; \ding{55}: incorrect.}
\label{tab:teacher_behavior_groups}
\setlength{\tabcolsep}{3pt}
\renewcommand{\arraystretch}{1.12}
\resizebox{\linewidth}{!}{\begin{tabular}{@{}lcccrrrr@{}}
\toprule
\multirow{2}{*}{Dataset} & \multicolumn{3}{c}{\shortstack{Teacher Correctness}} & \multicolumn{1}{c}{\multirow{2}{*}{$N$}} & \multicolumn{3}{c}{\shortstack{Acc. (\%)}} \\
\cmidrule(lr){2-4}\cmidrule(lr){6-8}
& RGB & TIR & RGB-T & & SFT & OPD & Ours \\
\midrule
\multirow{3}{*}{RGBT-GroundBench} & \ding{51} & \ding{55} & \ding{51} & 1,590 & 48.62 & 39.75 & \textbf{70.57} \\
& \ding{55} & \ding{51} & \ding{51} & 160 & 41.25 & 42.50 & \textbf{55.00} \\
& \ding{55} & \ding{55} & \ding{51} & 108 & 18.52 & 26.85 & \textbf{41.67} \\
\midrule
\multirow{3}{*}{Degraded-1K} & \ding{51} & \ding{55} & \ding{51} & 417 & 58.51 & 51.56 & \textbf{81.29} \\
& \ding{55} & \ding{51} & \ding{51} & 23 & 26.09 & 34.78 & \textbf{86.96} \\
& \ding{55} & \ding{55} & \ding{51} & 9 & 11.11 & \textbf{66.67} & 55.56 \\
\midrule
\multirow{3}{*}{All} & \ding{51} & \ding{55} & \ding{51} & 2,204 & 54.54 & 46.55 & \textbf{74.46} \\
& \ding{55} & \ding{51} & \ding{51} & 288 & 35.07 & 35.76 & \textbf{50.00} \\
& \ding{55} & \ding{55} & \ding{51} & 140 & 17.86 & 28.57 & \textbf{39.29} \\
\bottomrule
\end{tabular}}

\end{minipage}
\hfill
\begin{minipage}[t]{0.485\textwidth}
\centering
\scriptsize
\captionof{table}{Efficiency and paired RGB-T accuracy. All efficiency rows use the same paired-input measurement protocol; accuracy columns use the full-coverage paired evaluations.}
\label{tab:efficiency_profile}
\setlength{\tabcolsep}{3pt}
\renewcommand{\arraystretch}{1.15}
\footnotesize
\begingroup
\def\maTableRows{\toprule
\multirow{2}{*}{Model} & \multicolumn{2}{c}{Efficiency} & \multicolumn{2}{c}{Accuracy (\%)} \\
\cmidrule(lr){2-3}\cmidrule(lr){4-5}
& \shortstack{GPU~(GiB)} & \shortstack{Latency~(s)} & RGBT-GB & RGB-Th \\
\midrule
InternVL3.5-8B & 55.47 & 3.581 & 44.62 & 62.32 \\
Qwen3.5-0.8B & 1.93 & 0.390 & 27.79 & 62.59 \\
InternVL3.5-1B & 22.77 & 3.147 & 22.20 & 58.75 \\
InternVL3-1B & 15.58 & 2.923 & 13.06 & 47.04 \\
LLaVA-OneVision-0.5B & 3.33 & 0.561 & 0.40 & 39.01 \\
mPLUG-Owl3-1B & 4.43 & 0.731 & 0.00 & 44.44 \\
SmolVLM2-256M & \textbf{1.45} & 1.379 & 0.00 & 53.70 \\
SmolVLM2-500M & 1.88 & 1.412 & 0.00 & 51.99 \\
\midrule
\rowcolor{black!10}\textbf{MA-OPD (Ours)} & 2.36 & \textbf{0.369} & \textbf{65.09} & \textbf{62.70} \\
\bottomrule
}
\sbox0{\begin{tabular}{lrrrr}\maTableRows\end{tabular}}
\setlength{\tabcolsep}{\dimexpr\tabcolsep+(\linewidth-\wd0)/10\relax}
\begin{tabular}{lrrrr}
\maTableRows
\end{tabular}
\endgroup
\end{minipage}
\end{table*}\begin{figure*}[t]
\centering
\scriptsize
\includegraphics[width=\textwidth]{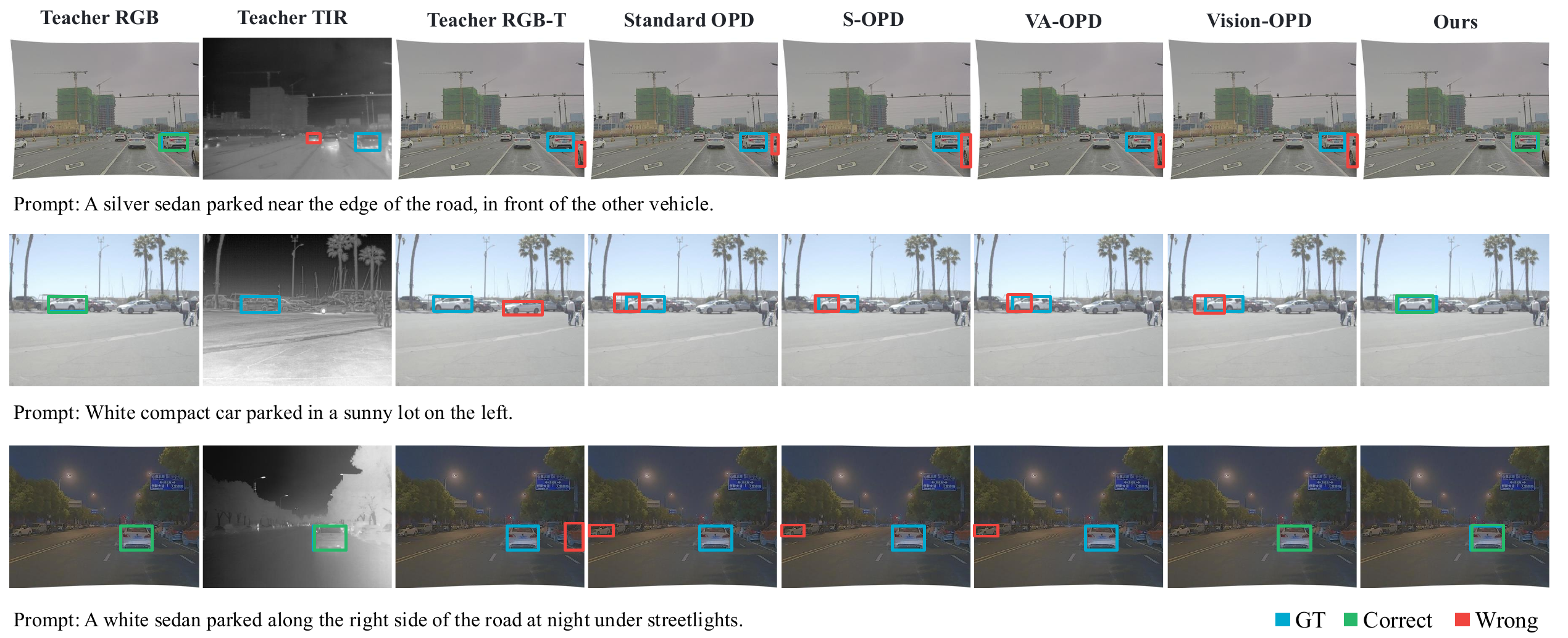}
\vspace{-10pt}
\captionsetup{type=figure}
\caption{Qualitative grounding comparison under paired RGB-T input. The figure compares grounding predictions from the teacher, baseline distillation methods, and Ours across representative RGB-T scenes.}
\vspace{-10px}
\label{fig:qualitative}

\end{figure*}}

\subsection{Teacher Behavior Groups}
\label{sec:teacher_behavior_groups}
We partition samples according to the frozen teacher's correctness patterns under RGB-only, TIR-only, and paired RGB-T inputs. The RGB-advantage group comprises samples where both RGB-only and paired RGB-T predictions are correct, but the TIR-only prediction is incorrect; the TIR-advantage group is defined conversely. The joint-benefit group consists of samples where both single-modality predictions are incorrect, but the paired prediction is correct. Table~\ref{tab:teacher_behavior_groups} reports the sample counts and paired-input accuracy of SFT, OPD and Ours. The All rows aggregate RGBT-GroundBench, Degraded-1K, DV-500, and RGB-Th with sample-count weighting. Ours consistently achieves the highest paired-input accuracy across all three groups, indicating that its improvements extend beyond samples dominated by either single modality to those benefiting from joint RGB-T evidence. Ours achieves $74.46\%$, $50.00\%$, and $39.29\%$ across the three groups. The gain suggests that interaction-aware supervision helps the student exploit complementary cross-modal evidence.

\subsection{Efficiency Analysis}

We profile the GPU memory consumption and inference latency of different VLMs. All nine rows are measured on the same paired samples after four warmups on one A100, using BF16, batch size one, and a 32-token output cap; each model uses its native inference adapter and compatible attention backend. GPU memory is the average per-sample peak reserved memory, and latency is the average generation time. Accuracy columns use the full-coverage paired evaluations. Under this controlled paired-input protocol, InternVL3.5-8B requires 55.47 GiB and 3.581 s per sample, while the original Qwen3.5-0.8B uses 1.93 GiB and 0.390 s. Ours uses 2.36 GiB and 0.369 s, giving comparable end-to-end latency with a small memory increase. These are end-to-end per-sample observations rather than length-normalized per-token throughput.

\subsection{Qualitative Analysis}
\label{sec:qualitative}

Figure~\ref{fig:qualitative} compares grounding predictions across three RGB-T scenes, illustrating cases where the teacher's paired RGB-T prediction fails despite useful single-modality cues. Across the roadside silver-sedan, daytime parking-lot, and nighttime-road examples, the teacher's joint prediction and OPD baselines produce shifted or incorrect boxes, whereas Ours more accurately localizes the target. In each example, a single-modality prediction identifies the target, while the paired prediction fails to produce an accurate box; Ours recovers the target from paired input. This pattern persists across varied illumination and challenging target configurations. These results suggest that evaluating multiple modality conditions along  on-policy trajectory helps transfer reliable modality evidence, thereby reducing errors from unreliable cross-modal fusion in challenging scenes.
\endgroup

\section{Conclusion}
\label{sec:conclusion}

We presented \emph{Modality-Aware On-Policy Distillation} (MA-OPD), an on-policy framework for compact RGB-T vision-language models. \emph{Modality-Specific Distillation} transfers reliable modality evidence, while \emph{Cross-modal Interaction Distillation} aligns the interaction induced by joint observations. This design addresses unreliable joint supervision and incomplete cross-modal transfer, while the deployed model retains the compact architecture. It supervises individual modality effects and their cross-modal interactions.

Across five RGB-T benchmarks, MA-OPD improves the multimodal understanding capabilities of compact students through better use of complementary RGB-T visual evidence. Ablations and modality-wise analyses show that the combined objectives preserve single-modality evidence and transfer cross-modal interactions into paired predictions.
\clearpage
\section*{LLM Usage Statement}
We used ChatGPT to assist with refining manuscript text, code and implementation. No AI tools were used to generate data or research ideas. The authors take full responsibility for all submitted content.
\end{document}